\pdfoutput=1
\documentclass{article}

\usepackage{microtype}
\usepackage{graphicx}
\usepackage{subcaption}
\usepackage{booktabs}
\usepackage{hyperref}

\usepackage[preprint]{icml2027}
\usepackage{colortbl}

\usepackage{amsmath}
\usepackage{amssymb}
\usepackage{mathtools}
\usepackage{amsthm}
\usepackage[capitalize,noabbrev]{cleveref}

\newtheorem{proposition}{Proposition}
\newtheorem{lemma}{Lemma}
\newtheorem*{propformal}{Proposition~\ref*{prop:reuse} (formal)}
\newcommand{\pit}{\pi_{\theta}}
\newcommand{\pis}{\pi_{\phi}}
\newcommand{\piT}{\pi_{T}}
\newcommand{\KL}{\mathrm{KL}}
\newcommand{\E}{\mathbb{E}}

\icmltitlerunning{Encore: Efficient On-Policy Distillation with Anchored Rollout Reuse}

\begin{document}

\twocolumn[
  \icmltitle{Why Use Rollouts Only Once?\\
    Encore: Efficient On-Policy Distillation with Anchored Rollout Reuse}

  \begin{icmlauthorlist}
    \icmlauthor{Yu Fei}{uci}
    \icmlauthor{Simin Fan}{epfl}
    \icmlauthor{Genglin Liu}{ucla}
    \icmlauthor{Feng Yao}{ucsd}
    \icmlauthor{Jingbo Shang}{ucsd}
    \icmlauthor{Sameer Singh}{uci}
  \end{icmlauthorlist}

  \icmlaffiliation{uci}{UC Irvine}
  \icmlaffiliation{epfl}{EPFL}
  \icmlaffiliation{ucla}{UCLA}
  \icmlaffiliation{ucsd}{UCSD}

  \icmlcorrespondingauthor{Yu Fei}{yu.fei@uci.edu}

  \icmlkeywords{on-policy distillation, knowledge distillation, rollout reuse, sample efficiency, language models}

  \vskip 0.3in
]

\printAffiliationsAndNotice{}

\begin{abstract}
  On-policy distillation (OPD) is an effective way to transfer the capabilities of a large language model to a smaller one: the student model is trained on its own rollouts, with the teacher scoring every token.
  Existing OPD methods sample a fresh batch of rollouts for every update and use it only once.
  As a result, sampling and teacher scoring take most of the training time.
  Does a rollout have to be discarded \emph{only} after one update? We propose \textbf{Encore}, a drop-in speed-up for OPD that reuses each batch for several passes.
  Since each reused pass moves the student further from the rollouts it trains on, Encore clips the importance ratio between the current student and the one that sampled the batch, as in PPO, to keep the two close.
  Across OPD and several of its variants on two 1.7B students, Encore with 2 to 8 passes trains up to $4.4\times$ faster and matches the accuracy of single-pass training on three math benchmarks.
  Simply repeating the standard update on the same batch overshoots instead: the response length swings and accuracy degrades.
  We then investigate why OPD tolerates reuse so well, and find that its gradients agree across batches (cosine 0.98 at the start of training, and well above RL throughout), so another pass over a batch does much of the work of a fresh one.
  In RL with a verifiable reward, this agreement is missing, and Encore loses half or more of the gain of single-pass training.
  Our findings motivate a closer study of the learning dynamics of OPD and RL, and more effective use of model rollouts.
\end{abstract}

\suppressfloats[t]
\begin{figure}[t]
  \centering
  \includegraphics[width=\columnwidth]{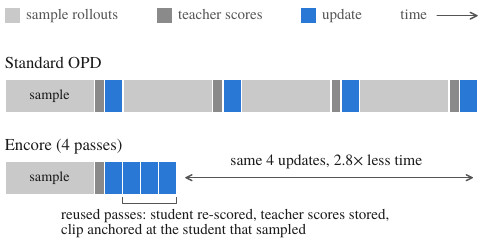}
  \caption{\textbf{Encore reuses each sampled batch for several passes.}
    Standard OPD samples a fresh batch and scores it with the teacher for every update. Encore takes several updates from each batch: the teacher's scores are kept from the first pass, and a clip anchored at the sampler keeps the student close to it. Block widths are the measured times for OPD on the base student.}
  \label{fig:teaser}
\end{figure}

\section{Introduction}
\label{sec:intro}

On-policy distillation (OPD) is now widely used to transfer the capabilities of a teacher language model to a student \citep{agarwal2024gkd,gu2024minillm,lu2025opd}.
The student samples its own rollouts, and the teacher scores every token of them, which gives a dense training signal on the states the student actually visits.
The same training update loop underlies a growing family of variants, including ones optimizing the objective  \citep{yang2026gopd,feng2026weaktostronggeneralizationdirectonpolicy}, changing the rollout sources \citep{zhao2026semiopd,wu2026lightning} and self-distillation \citep{zhao2026opsd, shenfeld2026selfdistillationenablescontinuallearning}.

While being dense, this signal is expensive to produce. The standard recipe draws a fresh batch of rollouts for every update and discards it afterwards.
As a result, sampling and the teacher scoring usually dominate training time, especially for long-horizon tasks \citep{kang2026asyncopd}. In our experiments, the two phases can take up to 84\% of the training time.
Existing remedies mostly focus on lowering the cost of obtaining a rollout: they truncate it \citep{zhang2026prefix,yang2026pruneopd}, sample or score it offline \citep{wu2026lightning,zhao2026semiopd}, or decouple sampling from training \citep{kang2026asyncopd,chen2026fopd}.
Nevertheless, a rollout typically still serves a single update.
Yet it carries far more supervision than a rollout in RL: a teacher target at every token, where an outcome reward gives one number for the whole rollout.
This motivates our central question: \emph{Does a rollout have to be discarded after one update?}

To answer it, we propose \textbf{Encore}, a simple drop-in speed-up for typical OPD methods that reuses each sampled batch for several passes (\cref{fig:teaser}).
Every pass uses the method's own training objective: the teacher's scores are kept from the first pass and only the student's log-probabilities are recomputed, so a reused pass costs neither sampling nor teacher scoring.
Reuse comes with a risk, however: a reused pass computes its update on rollouts that the current student did not sample, and the error this introduces grows with the distance between the current student and the sampler (with similar bounds as in \citet{schulman2015trpo}).
Encore therefore makes one addition, a PPO-style clip \citep{schulman2017ppo} anchored at the student that sampled the batch: once the current student's probability of a token has moved from the sampler's by more than a fixed factor, in the direction the update pushes it, the token stops contributing.
This keeps the student close to the one whose rollouts it trains on.
All other hyperparameters stay as they are.

\begin{figure}[t]
  \centering
  \includegraphics[width=\columnwidth]{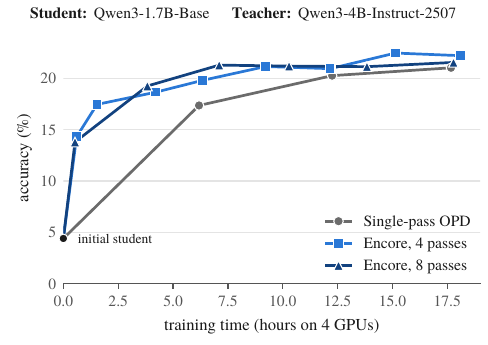}
  \caption{\textbf{Accuracy against training time}. Accuracy is the mean over AIME 2024, AIME 2025 and AMC 2023. Encore reaches the final accuracy of single-pass OPD training in $1.9\times$ (4 passes) and $2.5\times$ (8 passes) less training time, and with the same training time Encore ends up with higher accuracy.}
  \label{fig:time}
\end{figure}

We evaluate Encore on OPD and three of its variants: G-OPD \citep{yang2026gopd}, Semi-OPD \citep{zhao2026semiopd} and on-policy self-distillation \citep[OPSD;][]{zhao2026opsd}.
The students are Qwen3-1.7B-Base and Qwen3-1.7B in non-thinking mode \citep{yang2025qwen3}, and we report accuracy on three math benchmarks: AIME 2024, AIME 2025 and AMC 2023.
With 2 to 8 passes, Encore trains $1.5\times$ to $4.4\times$ faster than single-pass training and matches its accuracy (\cref{fig:time}): over the 15 Encore runs of OPD, G-OPD and Semi-OPD, it is $0.2$ points higher on average and $1.5$ points lower at worst.
The saved time can also be spent on further training, leading to further improvement.
For OPSD, whose loss takes a different form, Encore matches single-pass training at 2 passes ($1.7\times$ speed up), and its final accuracy varies far less across training seeds.

We confirm in experiments that the anchor is essential.
Without it, the updates of successive passes compound and overshoot: on the base student with 8 passes, the share of responses that run into the length cap swings between 5\% and 94\% across sampled batches, where Encore never exceeds 35\%.
This leads to worse accuracy than both Encore and single-pass training.
One large update that covers the same distance is no substitute either: with a learning rate 8 times larger it ends 3.2 points below Encore with 8 passes, and doubling the rate again makes training collapse.

We then investigate why OPD tolerates reuse so well.
Our key finding is a property of OPD itself: its gradients are highly aligned across batches.
The cosine between the gradients of two disjoint batches is 0.98 at the start of training, and although it falls to between 0.15 and 0.35 by the end, it stays well above its value under a verifiable outcome reward, which lies between $-0.02$ and $0.07$.
We hypothesize that, when the anchor keeps the student within the trust region, another pass over the old batch does much of the work of a fresh one.
Under a verifiable reward, where this alignment is missing, Encore stops paying off: the gain of GRPO \citep{shao2024deepseekmath} over the initial student drops from 7.4 points with one pass to 3.5 with 4 passes and 0.7 with 8.

We see our work as a first step toward understanding how OPD and RL differ in what they learn from a rollout, and toward training recipes that make fuller use of each rollout.

\section{Preliminaries: OPD and Its Variants}
\label{sec:prelim}

\textbf{Notation.}
A prompt $x$ is drawn from a dataset $\mathcal{D}$.
A policy generates a response $y = (y_1, \dots, y_H)$ token by token, and $s_t = (x, y_{<t})$ denotes the state before token $t$.
The student is $\pit$ and the teacher is $\piT$.

\textbf{On-policy distillation.}
The student samples a response $y \sim \pit(\cdot \mid x)$ and is trained to match the teacher on the states it visits, by minimizing the reverse KL divergence at every position:
\begin{equation}
  \mathcal{L}_{\text{OPD}}(\theta) = \E_{x \sim \mathcal{D},\, y \sim \pit} \Big[ \sum_{t=1}^{H} \KL\big( \pit(\cdot \mid s_t) \,\|\, \piT(\cdot \mid s_t) \big) \Big].
  \label{eq:opd}
\end{equation}
The states are treated as data: no gradient flows through the sampling of $y$.
Estimating the expectation over the next token with the sampled token gives a policy gradient with a per-token reward \citep{yang2026gopd,zhao2026semiopd}:
\begin{align}
  \nabla_\theta \mathcal{L}_{\text{OPD}} &= - \E \Big[ \sum\nolimits_t r_t \, \nabla_\theta \log \pit(y_t \mid s_t) \Big], \nonumber \\
  r_t &= \log \piT(y_t \mid s_t) - \log \pit(y_t \mid s_t).
  \label{eq:opdgrad}
\end{align}
One training step therefore has three phases: the student samples a batch of rollouts, the teacher scores every token of them, and the student is updated.

\textbf{A general form.}
A growing family of methods keeps this loop and changes the target, the source of the rollouts, or both.
We write them as
\begin{equation}
  \mathcal{L}(\theta) = \E_{x \sim \mathcal{D},\, y \sim \mu(\cdot \mid x)} \Big[ \sum_{t=1}^{H} \KL\big( \pit(\cdot \mid s_t) \,\|\, q_t \big) \Big],
  \label{eq:general}
\end{equation}
where $\mu$ is the policy that samples the rollouts and $q_t = q(\cdot \mid s_t)$ is the \emph{frozen target} at position $t$: a distribution over the next token that is computed by models that are not being trained.
The per-token reward is that of \cref{eq:opdgrad} with the target in place of the teacher, $r_t = \log q_t(y_t) - \log \pit(y_t \mid s_t)$.
\Cref{tab:family} lists some representative instances.
OPD samples from the current student, and its target is the teacher.
G-OPD \citep{yang2026gopd} extrapolates the target beyond the teacher, away from a reference model.
Semi-OPD \citep{zhao2026semiopd} keeps OPD's target and samples all rollouts once, from the initial student.
OPSD \citep{zhao2026opsd} takes as target the model itself, conditioned on a reference solution, and reverses the direction of the divergence.
Direct-OPD \citep{feng2026weaktostronggeneralizationdirectonpolicy} shifts the initial student by the change that RL induced in a weaker teacher.

Two properties are shared by every method of this form, and they are all that Encore needs.
First, the target depends only on the rollout, so it can be computed once and stored.
Second, the student enters only through its probabilities on the stored states, which a single forward pass recomputes for any later student.

\begin{table*}[t]
  \caption{\textbf{OPD and its variants as instances of \cref{eq:general}.} $\mu$ is the policy that samples the rollouts and $q_t$ the frozen target, which is computed once per rollout. $\pi_{\theta_0}$ is the initial student, $\pi_{\text{ref}}$ a reference model (in our runs, the initial student), and $\pi_{T_0}$ a teacher before its own RL training. A target given up to normalization ($\propto$) enters the reward unnormalized; this shifts the reward by a constant per position and leaves the expected gradient unchanged. Encore applies to every row; we evaluate the first four.}
  \label{tab:family}
  \centering
  \small
  \setlength{\tabcolsep}{5pt}
  \begin{tabular}{@{}llll@{}}
    \toprule
    Method & Rollouts $\mu$ & Frozen target $q_t$ & Loss at position $t$ \\
    \midrule
    OPD & current student $\pit$ & $\piT(\cdot \mid s_t)$ & $\KL\big(\pit(\cdot \mid s_t) \,\|\, q_t\big)$ \\
    G-OPD & current student $\pit$ & $\propto \piT^{\lambda}\, \pi_{\text{ref}}^{1 - \lambda}$ & $\KL\big(\pit(\cdot \mid s_t) \,\|\, q_t\big)$ \\
    Semi-OPD & initial student $\pi_{\theta_0}$, sampled once & $\piT(\cdot \mid s_t)$ & $\KL\big(\pit(\cdot \mid s_t) \,\|\, q_t\big)$ \\
    OPSD & current student $\pit$ & $\pi_{\theta_0}(\cdot \mid s_t, \text{solution})$ & $\KL\big(q_t \,\|\, \pit(\cdot \mid s_t)\big)$ over the top-$k$ tokens of $q_t$ \\
    Direct-OPD & current student $\pit$ & $\propto \pi_{\theta_0}\, (\piT / \pi_{T_0})^{1/\alpha}$ & $\alpha\, \KL\big(\pit(\cdot \mid s_t) \,\|\, q_t\big)$ \\
    \bottomrule
  \end{tabular}
\end{table*}

\section{Encore: Anchored Rollout Reuse}
\label{sec:method}
\subsection{The method}

We call one sweep of the optimizer over a batch a \emph{pass}.
Standard training gives every batch one pass; Encore gives it $K$ (\cref{alg:encore}).
Let $\phi$ denote the student's parameters at the first pass of a batch.
With fresh rollouts, $\pis$ is the student that sampled the batch, and we call it the \emph{sampler}.
At the first pass, Encore stores the frozen target $q_t$ and the sampler's log-probabilities of the sampled tokens.
At every pass, it runs the current student on the stored tokens and recomputes the reward and the importance ratio to the sampler:
\begin{equation}
  \begin{aligned}
    r_t(\theta) &= \log q_t(y_t) - \log \pit(y_t \mid s_t), \\
    \rho_t(\theta) &= \pit(y_t \mid s_t) \,/\, \pis(y_t \mid s_t).
  \end{aligned}
  \label{eq:rescore}
\end{equation}
The update then maximizes the clipped surrogate of PPO \citep{schulman2017ppo}:
\begin{equation}
  \begin{aligned}
    \mathcal{J}_{\text{Encore}}(\theta) = \E_{\text{batch}} \Big[ \sum\nolimits_t \min\big( & \rho_t\, \bar r_t, \\
      & \mathrm{clip}(\rho_t,\, 1 - \varepsilon,\, 1 + \varepsilon)\, \bar r_t \big) \Big],
  \end{aligned}
  \label{eq:encore}
\end{equation}
where $\bar r_t$ is the reward $r_t(\theta)$ at the start of the pass, held constant in the gradient, and $\varepsilon = 0.2$ throughout.
At the first pass $\rho_t = 1$, the clip is inactive, and the gradient is that of the underlying method (\cref{eq:opdgrad}), so Encore with $K = 1$ is the method itself.
At later passes, a token whose probability has left $[1 - \varepsilon, 1 + \varepsilon]$ relative to the sampler, in the direction its reward pushes it, no longer contributes. Two choices in this recipe matter.

\begin{algorithm}[t]
  \caption{Encore on top of an OPD-style method}
  \label{alg:encore}
  \begin{algorithmic}[1]
    \REQUIRE student $\pit$, target $q$, passes $K$, clip range $\varepsilon$
    \FOR{each batch of prompts}
      \STATE sample rollouts $y \sim \mu(\cdot \mid x)$ \hfill\COMMENT{as in the method}
      \STATE store $q_t$ and $\log \pis(y_t \mid s_t)$, with $\phi \leftarrow \theta$
      \FOR{$k = 1, \dots, K$}
        \STATE recompute $\log \pit(y_t \mid s_t)$, $r_t$ and $\rho_t$ (\cref{eq:rescore})
        \STATE update $\theta$ to increase $\mathcal{J}_{\text{Encore}}$ (\cref{eq:encore})
      \ENDFOR
    \ENDFOR
  \end{algorithmic}
\end{algorithm}

\textbf{The reward is re-scored.}
Because the target is stored, the reward of the \emph{current} student costs one forward pass and no call to the teacher.
Together with the ratio, re-scoring makes a reused pass exact at every stored state.
On a token that the current student sampled itself, the method's update $r_t\, \nabla_\theta \log \pit(y_t \mid s_t)$ is an unbiased estimate of the negative gradient of its loss at that state, as in \cref{eq:opdgrad}.
A stored token was sampled by $\pis$ instead, and the ratio corrects for exactly this.
For a token inside the clip range, the gradient of \cref{eq:encore} is the same update weighted by $\rho_t$, and its average over the sampler's choice of the token is
\begin{equation}
  \begin{aligned}
    \E_{y_t \sim \pis(\cdot \mid s_t)} & \big[ \rho_t\, r_t\, \nabla_\theta \log \pit(y_t \mid s_t) \big] \\
    &= \E_{y_t \sim \pit(\cdot \mid s_t)} \big[ r_t\, \nabla_\theta \log \pit(y_t \mid s_t) \big] \\
    &= - \nabla_\theta\, \KL\big( \pit(\cdot \mid s_t) \,\|\, q_t \big).
  \end{aligned}
  \label{eq:exact}
\end{equation}
The first step is the importance weighting, and the second holds because the reward is the current student's own: the result is the gradient of the loss of \cref{eq:general} for the \emph{current} student at that state.
In expectation, a reused pass therefore descends
\begin{equation}
  F(\phi, \theta) = \E_{x \sim \mathcal{D},\, y \sim \pis} \Big[ \sum\nolimits_t \KL\big( \pit(\cdot \mid s_t) \,\|\, q_t \big) \Big],
  \label{eq:F}
\end{equation}
the objective of \cref{eq:general} for the current student, on the states visited by the sampler.
A method that samples from the current student descends the same function at $\phi = \theta$.
A reused pass thus differs from a fresh one in a single respect: its states were written by an older student.

\textbf{The clip is anchored.}
The difference between a fresh and old pass is small when the current student stays close to the sampler, so that the two visit similar states (\cref{sec:theory}).
The reference of the ratio is therefore the sampler at every pass: the clip then limits how far the student moves over all the passes on a batch, and not only within one update.
We refer to reuse with neither the ratio to the sampler nor its clip as reuse \emph{without the anchor}: every pass then applies the method's own update $r_t\, \nabla_\theta \log \pit(y_t \mid s_t)$ to the stored tokens, as if the current student had sampled them.
Nothing then ties the student to the states it trains on, and \cref{sec:anchor} shows the consequence.

For a loss over several tokens per position, as in OPSD, the clip is applied to each entry: every one of the target's top-$k$ tokens has its own ratio to the sampler's probability of that token.
For rollouts sampled offline, as in Semi-OPD, the reference $\pis$ is the student at the first pass of the batch.

\subsection{What it saves}

A reused pass skips both sampling and teacher scoring.
Let $f$ be the share of a single-pass training step that these two phases take.
At an equal number of passes, Encore with $K$ passes per batch is then faster by about
\begin{equation}
  \text{speed-up}(K) \approx \frac{K}{1 + (K - 1)(1 - f)},
  \label{eq:speedup}
\end{equation}
which approaches $1 / (1 - f)$ for large $K$.
In our settings $f$ lies between 64\% and 84\% (\cref{tab:cost} in the appendix), so the limit lies between $2.8\times$ and $6.4\times$.

\subsection{How close is a reused pass to a fresh one?}
\label{sec:theory}

\Cref{eq:exact} leaves one gap between a reused pass and a fresh one: the states.
Let $g(\phi, \theta) = \nabla_\theta F(\phi, \theta)$ be the gradient of \cref{eq:F} with respect to the student being trained, with the sampler held fixed.
A fresh update of the method follows $-g(\theta, \theta)$, and a reused pass of Encore follows $-g(\phi, \theta)$.
A reused pass can stand in for a fresh one only if these two gradients are close, and a TRPO-style bound \citep{schulman2015trpo} says when they are.
In TRPO, a surrogate evaluated on the states of the old policy stays accurate as long as the new policy remains close to the old one.
Here, in the same way, the gap is controlled by how far the current student has moved from the sampler.

\begin{proposition}[informal]
  \label{prop:reuse}
  Consider a method of the form of \cref{eq:general} that samples from the current student.
  For a sampler $\pis$ and a current student $\pit$,
  \begin{equation*}
    \big\| g(\theta, \theta) - g(\phi, \theta) \big\| \le 2\, G \sum\nolimits_t \min\big( 1, \sqrt{D_t / 2} \big),
  \end{equation*}
  where $G$ bounds the gradient norm of the loss at a state, and
  \begin{equation*}
    D_t = \E_{y \sim \pis} \Big[ \sum\nolimits_{t' < t} \log \frac{\pis(y_{t'} \mid s_{t'})}{\pit(y_{t'} \mid s_{t'})} \Big]
  \end{equation*}
  is the KL divergence between the sampler and the current student over the tokens before position $t$.
\end{proposition}

The formal statement and its proof are in \cref{app:theory}.
The loss enters the bound only through $G$, so the direction of the divergence does not matter.
The distance $D_t$ involves the two students alone, and neither the loss nor the target: it is the expected sum of $-\log \rho_{t'}$ over the tokens before position $t$, the logarithm of the very ratio that Encore clips (\cref{eq:rescore}).
The proposition thus says what reuse costs: the further the student has moved from the sampler, the less a reused pass resembles a fresh one, and every pass on the same batch adds to that distance.
This is the role of the anchor.
The clip does not enforce a bound on $D_t$, but it removes the gradient of every token whose probability has left the range around the sampler's, and in our runs this keeps the divergence small over all the passes on a batch; without the anchor, it grows with every pass (\cref{sec:anchor} measures both).
The comparison with RL also shows where OPD has an advantage under reuse.
In RL the same decomposition holds with the advantage in place of the per-position loss, but an advantage is estimated from returns observed under the sampler and cannot be re-scored, whereas the reward of OPD is exact for the current student.
Finally, the bound gives the form of the dependence and not a number of passes: it is loose for long responses (\cref{app:theory}), and the range in which reuse works is established empirically.

\begin{table*}[t]
  \caption{\textbf{Encore matches single-pass training with $1.5\times$ to $4.4\times$ less training time.} Accuracy (\%) on each benchmark and the average of the three. Each block is one student and teacher. The row with a method's name is single-pass training; the rows below it add Encore with 2, 4 or 8 passes per batch, and all arms of a method take the same number of passes in total. In parentheses: the paired difference of the average to the single-pass run and its standard error. Speed-up is the training time of the single-pass run divided by that of the row. $^\dagger$OPSD: means over training seeds (four seeds for single pass and 2 passes, two for 4 and 8 passes); differences are taken seed by seed, and their standard error is over seeds.}
  \label{tab:main}
  \centering
  \small
  \setlength{\tabcolsep}{9pt}
\begin{tabular}{@{}lcccr@{\;}lc@{}}
\toprule
Method & AIME 2024 & AIME 2025 & AMC 2023 & \multicolumn{2}{c}{Average} & Speed-up \\
\midrule
\rowcolor{black!9}\multicolumn{7}{c}{\textbf{Student:} Qwen3-1.7B-Base (\emph{base})\qquad\textbf{Teacher:} Qwen3-4B-Instruct-2507} \\
Initial student & \phantom{0}1.5 & \phantom{0}0.6 & 11.1 & \phantom{0}4.4 &  & -- \\
\addlinespace[3pt]
OPD & 12.1 & \phantom{0}8.5 & 42.5 & 21.0 &  & 1.00$\times$ \\
\quad + Encore, 2 passes & 13.3 & \phantom{0}7.1 & 42.8 & 21.1 & {\scriptsize$(+0.0\pm0.7)$} & 1.76$\times$ \\
\quad + Encore, 4 passes & 14.0 & \phantom{0}6.7 & 40.1 & 20.3 & {\scriptsize$(-0.8\pm0.8)$} & 2.75$\times$ \\
\quad + Encore, 8 passes & 11.0 & \phantom{0}8.1 & 39.3 & 19.5 & {\scriptsize$(-1.5\pm0.7)$} & 4.39$\times$ \\
\addlinespace[3pt]
G-OPD & 13.5 & \phantom{0}7.7 & 39.1 & 20.1 &  & 1.00$\times$ \\
\quad + Encore, 2 passes & 13.3 & \phantom{0}7.7 & 41.0 & 20.7 & {\scriptsize$(+0.6\pm0.6)$} & 1.69$\times$ \\
\quad + Encore, 4 passes & 13.8 & \phantom{0}7.5 & 40.4 & 20.5 & {\scriptsize$(+0.4\pm0.7)$} & 2.77$\times$ \\
\quad + Encore, 8 passes & 12.9 & \phantom{0}6.5 & 40.0 & 19.8 & {\scriptsize$(-0.3\pm0.7)$} & 4.34$\times$ \\
\addlinespace[3pt]
\rowcolor{black!9}\multicolumn{7}{c}{\textbf{Student:} Qwen3-1.7B (\emph{non-thinking})\qquad\textbf{Teacher:} Qwen3-4B-Instruct-2507} \\
Initial student & 12.3 & 10.6 & 41.8 & 21.6 &  & -- \\
\addlinespace[3pt]
OPD & 39.6 & 29.6 & 67.7 & 45.6 &  & 1.00$\times$ \\
\quad + Encore, 2 passes & 40.2 & 27.7 & 67.9 & 45.3 & {\scriptsize$(-0.3\pm1.0)$} & 1.50$\times$ \\
\quad + Encore, 4 passes & 39.4 & 29.2 & 67.8 & 45.4 & {\scriptsize$(-0.2\pm1.0)$} & 2.18$\times$ \\
\quad + Encore, 8 passes & 42.7 & 31.5 & 69.4 & 47.9 & {\scriptsize$(+2.2\pm0.8)$} & 2.84$\times$ \\
\addlinespace[3pt]
G-OPD & 41.7 & 31.5 & 70.0 & 47.7 &  & 1.00$\times$ \\
\quad + Encore, 2 passes & 44.6 & 33.3 & 70.9 & 49.6 & {\scriptsize$(+1.9\pm1.0)$} & 1.69$\times$ \\
\quad + Encore, 4 passes & 42.3 & 34.0 & 70.0 & 48.7 & {\scriptsize$(+1.0\pm1.0)$} & 2.33$\times$ \\
\quad + Encore, 8 passes & 43.1 & 34.6 & 69.7 & 49.1 & {\scriptsize$(+1.5\pm1.0)$} & 3.25$\times$ \\
\addlinespace[3pt]
Semi-OPD & 44.0 & 34.8 & 73.2 & 50.6 &  & 1.00$\times$ \\
\quad + Encore, 2 passes & 41.2 & 34.8 & 72.4 & 49.5 & {\scriptsize$(-1.2\pm1.0)$} & 1.46$\times$ \\
\quad + Encore, 4 passes & 44.4 & 33.1 & 71.0 & 49.5 & {\scriptsize$(-1.1\pm0.9)$} & 2.01$\times$ \\
\quad + Encore, 8 passes & 45.4 & 36.9 & 72.7 & 51.7 & {\scriptsize$(+1.0\pm0.9)$} & 2.28$\times$ \\
\addlinespace[3pt]
\rowcolor{black!9}\multicolumn{7}{c}{\textbf{Student:} Qwen3-1.7B (\emph{non-thinking})\qquad\textbf{Teacher:} the same model, reading a reference solution} \\
Initial student & 12.3 & 10.6 & 41.8 & 21.6 &  & -- \\
\addlinespace[3pt]
OPSD$^\dagger$ & 19.4 & 13.4 & 46.8 & 26.5 &  & 1.00$\times$ \\
\quad + Encore, 2 passes & 18.9 & 14.5 & 47.7 & 27.0 & {\scriptsize$(+0.5\pm4.6)$} & 1.72$\times$ \\
\quad + Encore, 4 passes & 14.8 & 11.5 & 43.0 & 23.1 & {\scriptsize$(-4.6\pm2.6)$} & 2.92$\times$ \\
\quad + Encore, 8 passes & 13.9 & \phantom{0}9.7 & 39.5 & 21.0 & {\scriptsize$(-6.7\pm4.1)$} & 4.33$\times$ \\
\bottomrule
\end{tabular}

\end{table*}

\section{Experiments}
\label{sec:experiments}

\subsection{Setup}

\textbf{Methods and models.}
We evaluate Encore on OPD, G-OPD ($\lambda = 1.25$), Semi-OPD and OPSD.
The students are Qwen3-1.7B-Base (\emph{base}) and Qwen3-1.7B with thinking disabled (\emph{non-thinking}) \citep{yang2025qwen3}.
OPD and G-OPD are run on both students, Semi-OPD and OPSD on the non-thinking student.
The teacher is Qwen3-4B-Instruct-2507, except in OPSD, where it is the initial student reading the problem together with a reference solution.

\textbf{Training.}
OPD, G-OPD and Semi-OPD train on the 14,116 English math prompts of DAPO \citep{yu2025dapo}.
A batch has 64 prompts with 8 responses each, capped at 16,384 tokens for the base student and 4,096 for the non-thinking student.
OPSD follows the setting of its paper: 32 prompts with one response of up to 1,024 tokens, on problems with reference solutions from OpenThoughts \citep{guha2025openthoughts}.
\emph{Every arm of a setting takes the same number of passes} (72; 96 for OPSD), so Encore with $K$ passes samples $1/K$ as many batches, and we evaluate the final checkpoint of every arm.
We refer to the $k$-th pass of a run as training step $k$.
Encore uses $K \in \{2, 4, 8\}$ and changes nothing else.
Details are in \cref{app:setup}.

\textbf{Evaluation.}
We report accuracy on AIME 2024, AIME 2025 and AMC 2023, with 16 sampled responses per problem at temperature 1.0 and up to 31,744 new tokens.
\emph{Accuracy} is the unweighted mean of the three benchmark accuracies.
Differences between two models are paired by problem, and ``$\pm$'' is the standard error of such a difference.
Each arm is one training run, except for OPSD, where we report means over training seeds and ``$\pm$'' is the standard error over seeds.

\textbf{Cost.}
Training time is the sum of the times of all training steps (sampling, scoring and updates, without checkpointing and evaluation) on 4 RTX Pro 6000 GPUs.
For Semi-OPD it includes the offline sampling of the batches a run uses.

\subsection{Main results}

\Cref{tab:main} gives the results.
On OPD, G-OPD and Semi-OPD, single-pass training improves the initial student by 16 to 29 points, and Encore keeps this gain: over the 15 Encore runs, the difference to single-pass training is $+0.2$ points on average and lies between $-1.5$ and $+2.2$.
Only one run is more than two standard errors below its single-pass counterpart (OPD on the base student with 8 passes, $-1.5 \pm 0.7$).
The differences show no trend in the number of passes: averaged over the five settings, they are $+0.2$, $-0.1$ and $+0.6$ points at 2, 4 and 8 passes.

The speed-up ranges from $1.5\times$ to $4.4\times$ and follows the cost of sampling.
It is largest on the base student, whose rollouts are long and whose training spends 84\% of its time on sampling and teacher scoring, and smallest for Semi-OPD, which has already moved sampling out of the loop.
\Cref{eq:speedup} is close to the measured values: for OPD on the base student it gives $1.7\times$, $2.7\times$ and $3.8\times$ at 2, 4 and 8 passes, against a measured $1.8\times$, $2.8\times$ and $4.4\times$; on the non-thinking student $1.6\times$, $2.2\times$ and $2.7\times$, against $1.5\times$, $2.2\times$ and $2.8\times$.

\subsection{Spending the saved time}

Instead of stopping early, Encore can keep training.
We continue the 4-pass and 8-pass runs of OPD on the base student until they have used the training time of the single-pass run (\cref{fig:time}).
Accuracy keeps rising with further training: by $2.4 \pm 0.8$ points for 4 passes and $2.3 \pm 1.0$ for 8 passes beyond their 72-pass checkpoints.
At equal training time Encore is ahead of single-pass training early, by $2.4 \pm 0.9$ points after about 6 hours with 4 passes, and it is never behind.
At the end of the single-pass run the gap is $+1.2$ points with 4 passes and $+0.5$ with 8 passes.

\begin{figure*}[t]
  \centering
  \includegraphics[width=\textwidth]{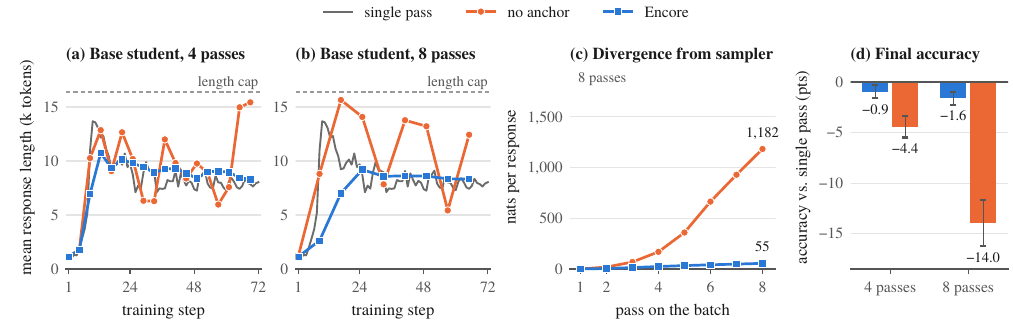}
  \caption{\textbf{Without the anchor, reuse overshoots.} (a, b) Mean response length of each sampled batch during OPD training of the base student, for reuse without the anchor, Encore and single-pass training. (c) Divergence of the student from the sampler at the start of each pass on a batch ($D_t$ of \cref{prop:reuse}, accumulated over the whole response), for the two runs with 8 passes; mean over the batches of a run. (d) Accuracy at the end of the runs in (a, b) relative to single-pass training (Encore: mean of the last two checkpoints; without the anchor: the final checkpoint), with the standard error of the paired difference.}
  \label{fig:anchor}
\end{figure*}

\subsection{OPSD}

\begin{table}[t]
  \caption{\textbf{OPSD over training seeds.} Accuracy (\%) of the final checkpoint. The initial student scores 21.6.}
  \label{tab:opsd}
  \centering
  \small
  \setlength{\tabcolsep}{4.5pt}
\begin{tabular}{@{}lrrrrrr@{}}
\toprule
 & \multicolumn{4}{c}{Training seed} & & \\
\cmidrule(lr){2-5}
Arm & 3 & 4 & 5 & 6 & Mean & SD \\
\midrule
Single pass & 24.5 & 30.8 & 33.6 & 17.2 & 26.5 & 7.3 \\
Encore, 2 passes & 27.5 & 26.0 & 25.1 & 29.5 & 27.0 & 1.9 \\
Encore, 4 passes & 22.5 & 23.6 & -- & -- & 23.1 & 0.7 \\
Encore, 8 passes & 21.9 & 20.1 & -- & -- & 21.0 & 1.3 \\
\bottomrule
\end{tabular}

\end{table}

OPSD differs from the other three methods in its loss, which matches the teacher's distribution over its top 16 tokens and has per-token pointwise divergence clipping. Its results differ as well (\cref{tab:opsd}).

\textbf{Single-pass OPSD is unstable across seeds.}
Four runs that differ only in the training seed end between 17.2\% and 33.6\% (standard deviation 7.3 points), and one of them ends below the initial student.
In all four, the student also adopts the layout of its teacher, which is prompted in thinking mode: in 33\% to 66\% of the test responses (52\% on average) it reasons first, writes the closing tag \texttt{</think>} and then states the solution again, although thinking is disabled; the initial student never does.

\textbf{With 2 passes, Encore matches the mean and removes most of the spread.}
The four Encore runs end between 25.1\% and 29.5\% (standard deviation 1.9), all above the initial student, with a mean of 27.0\% against 26.5\% for single-pass training, in $1.7\times$ less time.
Seed by seed the difference ranges from $-8.5$ to $+12.3$ points, so the two arms are level on average and not in every run.
The thinking layout is also less frequent, in 13\% to 30\% of the responses (22\% on average).

\textbf{With 4 and 8 passes the gain is lost.}
Both arms end near the initial student (23.1\% and 21.0\% on two seeds), and the thinking layout is almost absent: 2\% of the responses with 4 passes and none with 8.
Here the per-entry clip and the forward KL loss is the limit: at the reused passes, 5 to 8 of the 16 entries per position are outside the clip range and receive no gradient, so training is stable and learns little.
A trust region that suits these settings is left to future work.

\section{Why Reuse Needs the Anchor}
\label{sec:anchor}

To study the importance of the anchor, we rerun OPD with the same number of passes per batch and without the anchor (\cref{sec:method}); everything else stays the same.

\textbf{Training swings.}
Without the anchor, the response length of the base student swings from one sampled batch to the next (\cref{fig:anchor}a, b).
With 8 passes, the mean response length moves between about 5,000 and 16,000 tokens, and the share of responses that run into the length cap between 5\% and 94\%.
With Encore, the share peaks at 35\% early in training and stays below 14\% afterwards.
The student's distance from the sampler shows why (\cref{fig:anchor}c): at the last of 8 passes on a batch, the divergence from the sampler ($D_t$ of \cref{prop:reuse}, accumulated over the whole response) is 1,182 nats per response without the anchor and 55 with it.
Each batch pulls the student far away from the policy that sampled it.

\textbf{Accuracy degrades.}
At the end of training, the runs without the anchor are $4.4 \pm 1.1$ (4 passes) and $14.0 \pm 2.3$ (8 passes) points below single-pass training, against $0.9 \pm 0.6$ and $1.6 \pm 0.6$ with Encore (\cref{fig:anchor}d).
The drop grows with the number of passes, as the divergence from the sampler does.
The training signals agree (\cref{fig:noanchor} in \cref{app:results}): without the anchor, the training accuracy stays well below that of Encore (20\% against 31\% with 4 passes and 15\% against 29\% with 8, over the second half of training), and the gradient norm, which shrinks over the passes on a batch with Encore, grows instead and is about three times as large over the run.
With 8 passes it rises about fivefold again on the last batch, right before the final checkpoint.

\section{Why OPD Can Reuse Rollouts: Gradient Alignment}
\label{sec:gradient}

The anchor makes reuse safe.
It does not explain why a further pass over the same batch is \emph{useful}: if what a batch teaches were specific to that batch, more passes over it would not replace fresh batches.

\subsection{OPD's gradients agree across batches}

\textbf{Measurement.}
At a checkpoint, we sample 8 responses for each of 256 prompts, split the prompts into two halves, and compute the gradient of the training objective on each half.
We report the cosine between the two gradients, averaged over 35 balanced splits.
On the same rollouts we compute it for two rewards: OPD's reward (\cref{eq:opdgrad}), and the outcome reward of RL with a verifier, with the group-relative advantage of GRPO \citep{shao2024deepseekmath}.
\Cref{app:grad} gives the settings in full and all numbers.

\begin{figure}[t]
  \centering
  \includegraphics[width=\columnwidth]{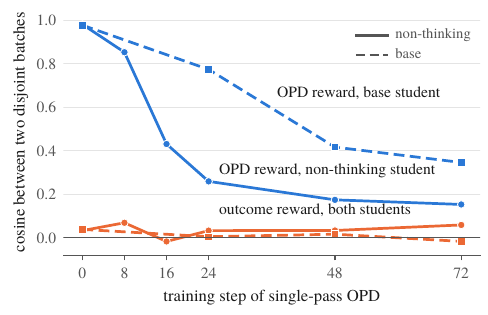}
  \caption{\textbf{Gradient alignment between two disjoint batches}, at checkpoints of single-pass OPD training, under OPD's reward and under a verifiable outcome reward on the same rollouts.}
  \label{fig:grad}
\end{figure}

\textbf{OPD gradients align much better than the ones of RL.}
Under OPD's reward the two gradients agree almost fully at the start of training: the cosine is 0.98 on both students (\cref{fig:grad}).
It decreases as the student approaches the teacher, to 0.15 on the non-thinking student and 0.35 on the base student after 72 passes.
Under the outcome reward it lies between $-0.02$ and $0.07$ at every checkpoint.
So throughout training, a substantial part of what one batch tells the student under OPD's reward is what any other batch would tell it; for two gradients with more than a billion coordinates, a cosine of 0.15 is far from chance.
Under the outcome reward this shared part is close to absent at the size of our batches.

Together with \cref{prop:reuse}, this gives our key finding.
\emph{As long as the anchor keeps the student within the trust region, a reused pass computes a valid OPD gradient, and because gradients agree across batches, that gradient points largely where the gradient of a fresh batch would.}

\subsection{Where alignment is missing: RL}

\begin{figure*}[t]
  \centering
  \includegraphics[width=\textwidth]{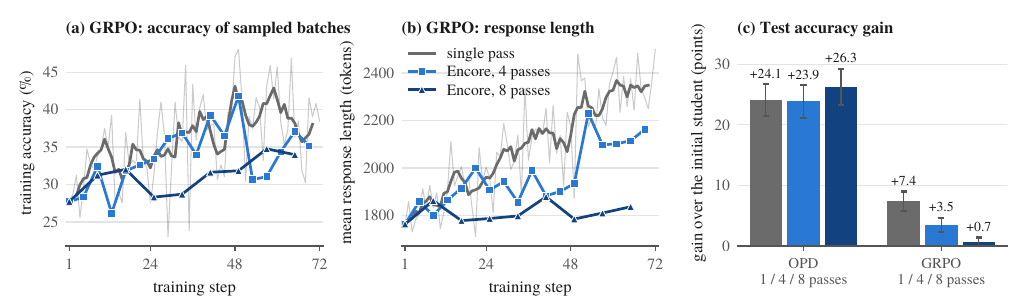}
  \caption{\textbf{Encore under a verifiable reward} (GRPO, non-thinking student; all arms take 72 passes). (a, b) Accuracy and mean response length of each sampled batch during training; the single-pass run is smoothed over 5 batches. (c) Gain in test accuracy over the initial student, for OPD and for GRPO.}
  \label{fig:rl}
\end{figure*}

If alignment is what makes reuse pay, reuse should pay little where alignment is missing.
We test this by applying Encore to GRPO on the non-thinking student, with the same data and schedule and no teacher.
With an outcome reward nothing can be re-scored, so Encore here is PPO with $K$ epochs per batch, anchored at the sampler.

\textbf{The gain shrinks with every added pass.}
Single-pass GRPO improves the initial student by $7.4 \pm 1.6$ points.
With 4 passes the gain is $3.5 \pm 1.2$ and with 8 passes $0.7 \pm 0.7$ (\cref{fig:rl}c), whereas OPD under the same recipe keeps its gain of 24 points.
Training is stable in all three runs; the passes simply stop paying off.

\textbf{What is lost is the slow, shared direction.}
In single-pass GRPO, the responses of the student grow steadily longer over training, from about 1,900 to 2,300 tokens in the sampled batches and from 2,195 to 3,693 tokens at test, and accuracy rises with them (\cref{fig:rl}a, b).
With 8 passes, the response length does not move (1,812 to 1,823 tokens in training, 2,263 at test).
We read this as follows.
The gradient of a batch under an outcome reward has a small part that is shared across batches, here a drift toward longer and more careful responses, and a large part that is specific to the prompts and samples of the batch.
A reused pass repeats both.
Since the specific part dominates, further passes mostly fit the batch at hand, and with fewer sampled batches the shared direction is followed less far.

The first reused passes are not worthless in RL.
At an equal number of sampled batches, the 4-pass run is slightly ahead of single-pass training ($+2.2 \pm 0.7$ points of training accuracy over batches 10 to 18), while the 8-pass run is not ($-0.4 \pm 1.0$ over batches 5 to 9).
A few passes add a little to each batch and further passes add nothing, whereas in OPD every pass counts as much as a fresh batch.

\section{Discussion}
\label{sec:discussion}

\begin{table}[t]
  \caption{\textbf{Large updates, Encore, and their combination} (OPD, base student). Learning rates are multiples of the rate of the single-pass reference in the first row; $K = 1$ is single-pass training and $K > 1$ is Encore. Time is training time in hours on 4 GPUs, and accuracy is in \%. The last group pairs the $16\times$ rate, at which every test response runs into the limit of 31,744 tokens, with Encore at the $4\times$ rate and 4 passes, which moves the student as far per batch. \Cref{app:results} gives the checkpoints behind each row.}
  \label{tab:lrmain}
  \centering
  \small
  \setlength{\tabcolsep}{9pt}
\begin{tabular}{@{}ccrr@{}}
\toprule
Learning rate & Passes $K$ & Time (h) & Accuracy \\
\midrule
1$\times$ & 1 & 19.4 & 21.2 \\
1$\times$ & 4 & 7.6 & 20.3 \\
1$\times$ & 8 & 4.6 & 19.7 \\
\midrule
4$\times$ & 1 & 5.3 & 19.7 \\
4$\times$ & 2 & 3.2 & 20.1 \\
\midrule
8$\times$ & 1 & 3.2 & 16.5 \\
\midrule
16$\times$ & 1 & 4.7 & 7.4 \\
4$\times$ & 4 & 3.8 & 20.0 \\
\bottomrule
\end{tabular}

\end{table}

\textbf{Is Encore just a larger learning rate?}
Several passes at a small learning rate and one pass at a large one both take more from each batch.
To understand the difference, we train the base student with $K$ anchored passes and a single update with $K$ times the learning rate (\cref{tab:lrmain}; the training curves and every checkpoint are in \cref{app:results}).

\emph{A large learning rate breaks training, and Encore is more stable.}
At 16 times the reference rate, most responses run into the length cap from the second batch on (45\% to 100\% of each batch) and training accuracy never exceeds 10\% (\cref{fig:lrcurves}).
At test, every response of its final checkpoint runs into the limit of 31,744 tokens, and it scores 7.4\%, against 21.2\% for the single-pass reference and 4.4\% for the initial student.
At 8 times, training is irregular (the share of responses at the cap goes 46\%, 68\%, 73\%, 8\%, 47\% over consecutive batches) and the final accuracy is $4.7 \pm 1.0$ points below the reference.
At 4 times, training is more stable and ends $1.6 \pm 0.7$ points below. With 8 anchored passes at the reference rate, the same distance per batch gives a smooth run that ends $3.2 \pm 0.7$ points above the 8-times update and $1.6 \pm 0.6$ below the reference, in $4.2\times$ less time than the reference.
With 4 passes, Encore and the 4-times update are level ($0.6 \pm 0.5$ in favor of Encore).

\emph{The two combine.}
At the largest rate that single-pass training tolerates here (4 times), adding 2 anchored passes reaches 20.1\% after 3.2 hours, where the single update runing for the same amount of steps takes 5.3 hours to achieve 19.7\%.
Adding 4 passes on top of $4\times$ rate reaches 20.0\% in 3.8 hours, while training with $16\times$ rate collapse (7.4\%).
These are the shortest runs at this level of accuracy in \cref{tab:lrmain}.

We do not claim that Encore replaces a well-chosen learning rate: where a larger rate is stable, it is an effective speed-up of its own (\cref{tab:lrmain}).
The two act on different quantities.
A larger rate reduces the number of updates, and Encore reduces the number of sampled batches per update; Encore also stays stable at a distance per batch at which a single update does not.

\begin{figure}[t]
  \centering
  \includegraphics[width=\columnwidth]{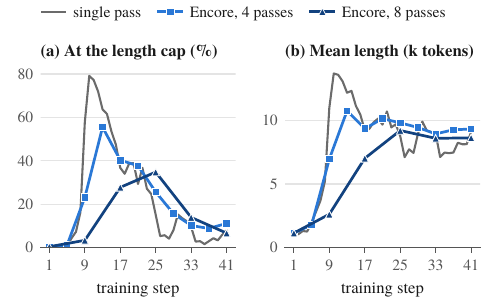}
  \caption{\textbf{The early surge in response length} (OPD, base student). (a) Share of each sampled batch that runs into the length cap. (b) Mean response length of each sampled batch. Encore samples a batch only every 4th or 8th step.}
  \label{fig:length}
\end{figure}

\textbf{A smoother surge in response length.}
Length inflation is a known problem of OPD: during training, the student's responses can grow abruptly until many of them run into the generation budget \citep{luo2026demystifying,zhao2026decoupling,yang2026eos}.
It also slows training down, because longer responses take longer to sample and to score.
In OPD training of the base student, the response length surges early: for several steps, most responses run into the length cap before the length settles (\cref{fig:length}), and a step at the peak takes about twice as long as a step after the surge.
With Encore, the surge is smoother.
The share of responses at the cap peaks at 79\% in single-pass training and at 55\% and 35\% with 4 and 8 passes, and the mean response length peaks at 13,700 tokens against 10,700 and 9,200.

\textbf{How many passes?}
We use the same fixed number of passes on every batch.
With the anchor, however, the passes on a batch are not equally useful: at every further pass more tokens run into the clip, and the update signal gets weaker (\cref{fig:passes} in \cref{app:passes}).
In the 8-pass run on the base student, the share of clipped tokens grows from 0.5\% at the first pass to 5.2\% at the eighth, and the gradient norm falls to 55\% of its first-pass value at the third pass and to 30\% at the eighth.
Both quantities are available during training at no cost, which suggests choosing the number of passes for each batch: keep a batch while a further pass is expected to make more progress per second than the first pass on a fresh batch, for example while its gradient norm relative to the first pass exceeds $\sqrt{c_{\text{reuse}} / c_{\text{fresh}}}$, the square root of the cost ratio of a reused pass and a pass that samples.
\Cref{app:passes} gives the rule and the measurements behind it.
We leave the broader direction of choosing dynamically how many times to reuse a batch as future work.

\textbf{Rethinking how OPD uses rollouts.}
OPD is usually trained with pipelines built for RL, and many of its settings are inherited from them: rollouts are discarded after a single update, a batch holds hundreds of responses, and every prompt is sampled several times.
Our results question the first of these settings.
As long as the updated student stays close to the sampler, the OPD objective tolerates stale rollouts much better than RL does: its per-token reward can be re-scored exactly for the current student, and its gradients align much better across batches (\cref{sec:gradient}).
The same properties suggest a second look at the other settings, for example whether OPD needs a batch of the size used in RL, or several responses per prompt.
We leave these questions to future work.

\section{Related Work}
\label{sec:related}

\textbf{On-policy distillation.}
Distilling on the student's own samples addresses the mismatch between training and inference of distillation on fixed data \citep{agarwal2024gkd,gu2024minillm}, and has become a standard way to post-train language models \citep{lu2025opd,song2026survey}.
Variants change the reward \citep{yang2026gopd,feng2026weaktostronggeneralizationdirectonpolicy}, the source of the rollouts \citep{zhao2026semiopd,wu2026lightning}, or the teacher \citep{zhao2026opsd,shenfeld2026selfdistillationenablescontinuallearning}.
Encore is orthogonal to these choices: it applies to any method of the form of \cref{eq:general}.

\textbf{Making OPD cheaper.}
Most work on the cost of OPD makes a rollout cheaper to obtain.
Rollouts are truncated \citep{zhang2026prefix,yang2026pruneopd}, sampled or scored offline \citep{wu2026lightning,zhao2026semiopd}, or produced asynchronously by an older student \citep{kang2026asyncopd,chen2026fopd}.
\citet{hu2026moving} study when to resample during training and use each trajectory once.
These methods and Encore compose: Encore reduces the number of rollouts that are needed, whatever a rollout costs, and our Semi-OPD rows combine it with offline sampling.
\citet{fu2026oneshot} train on a fixed set of trajectories of a single query and name reuse under a trust region as future work.
The closest work on reusing rollouts is from \citet{zheng2026cloopd}, which is an OPD variant that takes two or three passes over each teacher-scored batch with the advantage of the first pass plus additional designs on target calibration.
Different from their work, Encore is a simple and general plug-in for typical OPD methods, which holds the number of updates fixed and re-scores the reward at every pass.
We also study what makes reuse safe and why it works over a wider range of passes, especially showing insights on why OPD tolerates reuse where RL does not.

\textbf{Trust regions in OPD.}
\citet{xing2026tropd} restrict OPD to regions where the teacher's supervision is reliable, and \citet{xie2026topd} construct a proximal teacher to control the variance of the gradient.
Both stabilize single-pass training.
Our trust region has a different purpose: it bounds the distance between the student and the policy that sampled a batch, so that the batch can be used again.

\textbf{Reusing samples in RL for language models.}
Several epochs per batch are standard in PPO \citep{schulman2017ppo}, and recent work reuses samples in RL and preference optimization of language models through replay \citep{liu2025lorr,jiang2026r3}, reuse of past correct responses \citep{zhang2025ar3po}, or off-policy value learning \citep{wang2026reval}.
We do not study RL in its own right.
Our point is a contrast: with the same anchored recipe, further passes are worth as much as fresh batches under OPD's reward and little under an outcome reward, in line with the alignment of their gradients.

\section{Conclusion}
\label{sec:conclusion}

In this work, we asked whether a rollout in on-policy distillation has to be discarded after one update, and found that it does not.
Our method, Encore, reuses each sampled batch for several passes and substantially speeds up the training of OPD and its variants, while matching the accuracy of single-pass training.
Anchoring the student to the sampler keeps training stable under reuse, and our key finding helps explain why reuse works well for OPD: its gradients are highly aligned across batches, so a further pass over an old batch does much of the work of a fresh one.
More broadly, our results suggest a second look at the training settings that OPD has inherited from RL pipelines, such as the number of passes on a batch, the batch size and the number of responses per prompt.
Our findings motivate a closer study of how OPD and RL differ in what they learn from a rollout.

\bibliography{refs}
\bibliographystyle{icml2027}

\newpage
\appendix
\onecolumn

\section{Formal Statement and Proof of \cref{prop:reuse}}
\label{app:theory}

\subsection{Setting and notation}

Prompts are drawn from a finite dataset $\mathcal{D}$ and tokens from a finite vocabulary $\mathcal{V}$.
A response has $H$ positions; one that ends earlier is padded with a token that every policy emits with probability one from then on, so that padded positions contribute nothing to any quantity below.
At every other state $s$, the student $\pit(\cdot \mid s)$ gives positive probability to every token, as a softmax output does, and is differentiable in $\theta$.
As in the main text, $s_t = (x, y_{<t})$, and $P_{\phi,t}$ denotes the distribution of $s_t$ when $x \sim \mathcal{D}$ and $y \sim \pis(\cdot \mid x)$.
All gradients are with respect to $\theta$.

We consider a method of the form of \cref{eq:general} that samples its rollouts from the current student, and write $\ell_\theta(s)$ for its loss at a state $s$: the divergence $\KL( \pit(\cdot \mid s) \,\|\, q(\cdot \mid s) )$ of \cref{eq:general}, or the same divergence in the other direction.
Part (ii) of the proposition uses only that $\ell_\theta(s)$ is differentiable in $\theta$.
Let
\begin{equation*}
  F(\phi, \theta) = \sum_{t=1}^{H} \E_{s \sim P_{\phi,t}} \big[ \ell_\theta(s) \big], \qquad
  g(\phi, \theta) = \sum_{t=1}^{H} \E_{s \sim P_{\phi,t}} \big[ \nabla \ell_\theta(s) \big], \qquad
  G_\theta = \max_s \| \nabla \ell_\theta(s) \|.
\end{equation*}
$F$ is the function of \cref{eq:F}, and $g(\phi, \theta)$ is its gradient with respect to its second argument, since $P_{\phi,t}$ does not depend on $\theta$.
The maximum is over the finitely many states that $\pis$ or $\pit$ can reach.
The expected update of the method itself is $-g(\theta, \theta)$, the gradient of its loss on states written by the current student, with the states held fixed.
We call it the \emph{fresh} update.

Part (i) concerns the reverse KL of \cref{eq:general}, with a target that gives every token positive probability.
Let $A_\theta(s, a) = \log q(a \mid s) - \log \pit(a \mid s)$ be the reward of token $a$ at state $s$, so that $A_\theta(s_t, y_t)$ is the reward $r_t(\theta)$ of \cref{eq:rescore}.
Then
\begin{equation}
  \ell_\theta(s) = \KL\big( \pit(\cdot \mid s) \,\|\, q(\cdot \mid s) \big) = - \sum_{a \in \mathcal{V}} \pit(a \mid s)\, A_\theta(s, a).
  \label{eq:rewardform}
\end{equation}
A target that is used unnormalized shifts $A_\theta(s, a)$ by a constant per state.
This changes neither $\nabla \ell_\theta(s)$ nor the right-hand side of \cref{lem:state}, because $\sum_a \pit(a \mid s)\, \nabla \log \pit(a \mid s) = 0$.

\begin{lemma}
  \label{lem:state}
  If $\ell_\theta$ has the form of \cref{eq:rewardform}, then for every state $s$,
  \begin{equation*}
    \nabla \ell_\theta(s) = - \sum_{a \in \mathcal{V}} \pit(a \mid s)\, A_\theta(s, a)\, \nabla \log \pit(a \mid s).
  \end{equation*}
\end{lemma}

\begin{proof}
  The target does not depend on $\theta$, so $\nabla A_\theta(s, a) = - \nabla \log \pit(a \mid s)$.
  With $\nabla \pit(a \mid s) = \pit(a \mid s)\, \nabla \log \pit(a \mid s)$,
  \begin{equation*}
    \nabla \ell_\theta(s) = - \sum_a \pit(a \mid s)\, A_\theta(s, a)\, \nabla \log \pit(a \mid s) + \sum_a \pit(a \mid s)\, \nabla \log \pit(a \mid s),
  \end{equation*}
  and the last sum is $\nabla \sum_a \pit(a \mid s) = 0$.
\end{proof}

For OPD, with the states drawn from the student itself, \cref{lem:state} gives \cref{eq:opdgrad}.

\subsection{Statement and proof}

\begin{propformal}
  Let $\phi$ and $\theta$ be two parameter vectors in the setting above.
  \begin{enumerate}
    \item[(i)] \emph{A reused pass is exact on the sampler's states.}
      Suppose that $\ell_\theta$ has the form of \cref{eq:rewardform}.
      For a response $y \sim \pis(\cdot \mid x)$, let
      \begin{equation*}
        \hat g(\theta; x, y) = \sum_{t=1}^{H} \rho_t(\theta)\, r_t(\theta)\, \nabla \log \pit(y_t \mid s_t),
      \end{equation*}
      with $r_t$ and $\rho_t$ as in \cref{eq:rescore}.
      This is the gradient of the Encore objective (\cref{eq:encore}) at $\theta$ when the reward is re-scored at $\theta$ and no token is clipped.
      Then
      \begin{equation*}
        \E_{x \sim \mathcal{D},\, y \sim \pis} \big[ \hat g(\theta; x, y) \big] = - g(\phi, \theta).
      \end{equation*}
    \item[(ii)] \emph{Its distance to the fresh update is bounded by the shift of the states.}
      For any per-position loss $\ell_\theta$,
      \begin{equation*}
        \big\| g(\theta, \theta) - g(\phi, \theta) \big\| \;\le\; 2\, G_\theta \sum_{t=1}^{H} \mathrm{TV}\big( P_{\theta,t},\, P_{\phi,t} \big) \;\le\; 2\, G_\theta \sum_{t=1}^{H} \min\big( 1, \sqrt{D_t / 2} \big),
      \end{equation*}
      where $\mathrm{TV}$ is the total variation distance and
      \begin{align*}
        D_t &= \E_{x \sim \mathcal{D},\, y \sim \pis} \Big[ \sum_{t' = 1}^{t - 1} \log \frac{\pis(y_{t'} \mid s_{t'})}{\pit(y_{t'} \mid s_{t'})} \Big] \\
            &= \sum_{t' = 1}^{t - 1} \E_{s \sim P_{\phi,t'}} \Big[ \KL\big( \pis(\cdot \mid s) \,\|\, \pit(\cdot \mid s) \big) \Big] = \KL\big( P_{\phi,t} \,\|\, P_{\theta,t} \big).
      \end{align*}
      $D_t$ is a distance between the two students and does not depend on the loss.
  \end{enumerate}
\end{propformal}

\begin{proof}
  \emph{Part (i).}
  Fix a position $t$ and a state $s$ with $P_{\phi,t}(s) > 0$.
  Given $s_t = s$, the token $y_t$ is drawn from $\pis(\cdot \mid s)$, so
  \begin{align*}
    \E \big[ \rho_t\, r_t\, \nabla \log \pit(y_t \mid s_t) \,\big|\, s_t = s \big]
    &= \sum_a \pis(a \mid s)\, \frac{\pit(a \mid s)}{\pis(a \mid s)}\, A_\theta(s, a)\, \nabla \log \pit(a \mid s) \\
    &= \sum_a \pit(a \mid s)\, A_\theta(s, a)\, \nabla \log \pit(a \mid s) \;=\; - \nabla \ell_\theta(s),
  \end{align*}
  where the ratio is well defined because $\pis(a \mid s) > 0$, and the last step is \cref{lem:state}.
  Taking the expectation over $s_t \sim P_{\phi,t}$ and summing over $t$ gives $\E[\hat g] = - \sum_t \E_{s \sim P_{\phi,t}} [ \nabla \ell_\theta(s) ] = - g(\phi, \theta)$.
  It remains to relate $\hat g$ to \cref{eq:encore}.
  When the clip is inactive for a token, its term in \cref{eq:encore} is $\rho_t\, \bar r_t$ with $\bar r_t$ held constant, and $\nabla \rho_t = \rho_t\, \nabla \log \pit(y_t \mid s_t)$, so its gradient is $\rho_t\, \bar r_t\, \nabla \log \pit(y_t \mid s_t)$.
  With $\bar r_t = r_t(\theta)$ this is the term of $\hat g$.

  \emph{Part (ii).}
  By the definition of $g$,
  \begin{equation*}
    g(\theta, \theta) - g(\phi, \theta) = \sum_{t=1}^{H} \sum_s \big[ P_{\theta,t}(s) - P_{\phi,t}(s) \big]\, \nabla \ell_\theta(s).
  \end{equation*}
  The triangle inequality and $\| \nabla \ell_\theta(s) \| \le G_\theta$ give
  \begin{equation*}
    \big\| g(\theta, \theta) - g(\phi, \theta) \big\| \le G_\theta \sum_{t=1}^{H} \sum_s \big| P_{\theta,t}(s) - P_{\phi,t}(s) \big| = 2\, G_\theta \sum_{t=1}^{H} \mathrm{TV}\big( P_{\theta,t},\, P_{\phi,t} \big),
  \end{equation*}
  which is the first inequality.
  For the second, a total variation distance is at most 1, and by Pinsker's inequality $\mathrm{TV}( P_{\theta,t}, P_{\phi,t} ) \le \sqrt{ \KL( P_{\phi,t} \,\|\, P_{\theta,t} ) / 2 }$.
  It remains to show that this divergence equals $D_t$, in each of its forms.
  A state $s = (x, y_{<t})$ has probability $P_{\phi,t}(s) = \mathcal{D}(x) \prod_{t' < t} \pis(y_{t'} \mid s_{t'})$ under the sampler and the same product with $\pit$ under the student, so
  \begin{equation*}
    \log \frac{P_{\phi,t}(s)}{P_{\theta,t}(s)} = \sum_{t' = 1}^{t - 1} \log \frac{\pis(y_{t'} \mid s_{t'})}{\pit(y_{t'} \mid s_{t'})}.
  \end{equation*}
  The expectation of the left-hand side under $P_{\phi,t}$ is $\KL( P_{\phi,t} \,\|\, P_{\theta,t} )$, and that of the right-hand side is the first form of $D_t$.
  Moreover, under $P_{\phi,t}$ the pair $(s_{t'}, y_{t'})$ is distributed as $s_{t'} \sim P_{\phi,t'}$ followed by $y_{t'} \sim \pis(\cdot \mid s_{t'})$, so the expectation of the term $t'$ is $\E_{s \sim P_{\phi,t'}} [ \KL( \pis(\cdot \mid s) \,\|\, \pit(\cdot \mid s) ) ]$, which gives the second form.
\end{proof}

\subsection{Remarks}

\textbf{What part (i) leaves out.}
Three qualifications apply in practice.
First, the clip removes the tokens whose ratio has left $[1 - \varepsilon, 1 + \varepsilon]$ in the direction of their reward: 0.5\% to 0.6\% of the tokens at a first pass, and 1.1\%, 2.4\% and 5.2\% at the last of 2, 4 and 8 passes on the base student.
Second, the reward is re-scored once per pass, so with the four updates per pass of our main runs it is up to three updates old.
Third, part (i) needs the tokens to be sampled by $\pis$ and the loss to have the form of \cref{eq:rewardform}.
With rollouts sampled offline, as in Semi-OPD, the tokens come from the initial student, so the ratio to the student at the first pass of a batch limits the movement on the batch but does not correct for the sampling, which the method itself does not do either.
With the forward KL over the target's top-$k$ tokens, as in OPSD, no token is sampled: the loss can be recomputed exactly at a stored state, the per-entry ratio serves as a trust region only, and the gradient of the clipped objective is that of the loss where the ratio is 1.
Part (ii) needs neither condition on the loss: it holds for any per-position loss when the rollouts come from the current student. With offline rollouts the states are the same at every pass, and there is no shift to bound.

\textbf{Without the ratio.}
If the ratio is dropped, the average of part (i) becomes $\sum_a \pis(a \mid s)\, A_\theta(s, a)\, \nabla \log \pit(a \mid s) = - \nabla\, \tfrac12 \sum_a \pis(a \mid s) \big( \log \pit(a \mid s) - \log q(a \mid s) \big)^2$.
This is a regression of the student's log-probabilities on the target's with the tokens weighted by the sampler's probabilities, so a token that the student has since made unlikely keeps its full weight.

\textbf{The fresh update is itself a surrogate.}
Let $J(\theta) = F(\theta, \theta)$ be the loss with the student writing its own states; for OPD it is the reverse KL between whole responses.
Since the probability of a state is the product of the probabilities of its tokens, $\nabla P_{\theta,t}(s) = P_{\theta,t}(s) \sum_{t' < t} \nabla \log \pit(y_{t'} \mid s_{t'})$, and
\begin{equation*}
  \nabla J(\theta) = g(\theta, \theta) + \E_{x \sim \mathcal{D},\, y \sim \pit} \Big[ \sum_{t=1}^{H} \nabla \log \pit(y_t \mid s_t) \sum_{t' > t} \ell_\theta(s_{t'}) \Big].
\end{equation*}
The fresh update follows only the first term, with the states held fixed (\cref{eq:opdgrad} for OPD), and drops the second, which charges each token with the loss at all later states.
So the method already descends $F(\phi, \cdot)$ at $\phi = \theta$ and then samples new states; reuse keeps this surrogate and takes the states from an older student.
A consequence is that neither comes with an improvement guarantee for $J$, with one pass or with several.

\textbf{Why the bound gives no number of passes.}
The bound grows with the position in the response.
At the last of 4 passes of Encore on the base student, the measured divergence from the sampler is 19 nats per response.
Spread evenly over the response, this keeps $\sqrt{D_t / 2}$ below 1 only for the first tenth of the positions (about 800 of 7,600 tokens); beyond them the bound is vacuous, yet reuse works.
An unlikely prefix is not a useless one: what matters is whether the loss and its gradient at the sampler's states resemble those at the student's own states, which a bound through the probability of exact prefixes cannot see.

\textbf{Relation to TRPO and to RL.}
The surrogate of TRPO \citep{schulman2015trpo} evaluates the advantage of the old policy, under the actions of the new policy, on the states of the old policy, and the gap to the true return is bounded by the KL divergence between the two policies.
$F(\phi, \cdot)$ plays the role of that surrogate, and part (ii) is the corresponding bound; it is stated for the gradient that the student follows and not for the value of an objective.
What differs is the weight of a state.
In OPD and its variants it concerns one token and is known exactly for the current student after one forward pass.
In RL an advantage sums rewards over the rest of the response and is estimated from continuations sampled under the sampler, so it cannot be re-scored for the current student.

\section{Experimental Details}
\label{app:setup}

\begin{table}[h]
  \caption{\textbf{Settings.} A batch is prompts $\times$ responses per prompt; cap is the maximum response length in tokens. Every arm of a setting takes the same number of passes.}
  \label{tab:settings}
  \centering
  \small
  \setlength{\tabcolsep}{4.5pt}
  \begin{tabular}{@{}lllrrlrl@{}}
    \toprule
    Setting & Methods & Student & Batch & Cap & Updates per pass, rate & Passes & Encore $K$ \\
    \midrule
    \Cref{tab:main} & OPD, G-OPD & Base & $64 \times 8$ & 16,384 & 4 at $10^{-6}$ & 72 & 2, 4, 8 \\
    \Cref{tab:main} & OPD, G-OPD, Semi-OPD & Non-thinking & $64 \times 8$ & 4,096 & 4 at $10^{-6}$ & 72 & 2, 4, 8 \\
    \Cref{tab:main} & OPSD & Non-thinking & $32 \times 1$ & 1,024 & 1 at $5 \times 10^{-6}$ & 96 & 2, 4, 8 \\
    \Cref{fig:time} & OPD & Base & $64 \times 8$ & 16,384 & 4 at $10^{-6}$ & 200, 264 & 4, 8 \\
    \Cref{sec:anchor}, anchor & OPD & Base & $64 \times 8$ & 16,384 & 1 at $4 \times 10^{-6}$ & 72 & 4, 8 \\
    \Cref{sec:discussion}, rate & OPD & Base & $64 \times 8$ & 16,384 & 1 at $4 \times 10^{-6}$ (reference) & 72 & 4, 8 \\
    \Cref{sec:gradient}, RL & GRPO & Non-thinking & $64 \times 8$ & 4,096 & 4 at $10^{-6}$ & 72 & 4, 8 \\
    \bottomrule
  \end{tabular}
\end{table}

\textbf{Training.}
All runs fine-tune all weights with AdamW and clip the gradient norm at 1.0.
Rollouts are sampled at temperature 1.0.
With four updates per pass, an update uses 128 responses; the reward and the ratio are recomputed once per pass.
In the runs of \cref{sec:anchor} and the learning-rate comparison of \cref{sec:discussion}, a pass is one update on all 512 responses of the batch.
Without the anchor, the reference of the ratio is the current student and not the sampler, so the ratio is 1 and no token is clipped.
The teacher scores the student's responses under its own chat template.
In G-OPD the reference model is the initial student, scored once per sampled batch.
For Semi-OPD, 8 responses per prompt are sampled once from the initial student; its reported time includes this sampling for the batches a run uses.
One training run was made per arm (one training seed, which fixes the order of the prompts and the sampling), except for OPSD.

\textbf{OPSD.}
The student is the non-thinking student and the teacher the initial student, prompted in thinking mode with the problem and its reference solution.
The loss is the forward KL over the teacher's top 16 tokens with the pointwise clip of \citet{zhao2026opsd}.
Our runs differ from that paper in four ways: we fine-tune all weights and not a LoRA adapter, we use the top 16 tokens and not the full vocabulary, we sample at temperature 1.0 and not 1.1, and we evaluate with thinking disabled.

\textbf{RL.}
GRPO uses the non-thinking student, the same prompts and schedule as OPD, no teacher, and a verifier that compares the last boxed answer with the reference.

\textbf{Evaluation.}
AIME 2024 and AIME 2025 have 30 problems each and AMC 2023 has 83.
We sample 16 responses per problem at temperature 1.0 and top-$p$ 1.0 with up to 31,744 new tokens.
For a paired difference, per-problem differences are averaged within each benchmark and then over the three benchmarks, and the standard error combines the three.

\textbf{Cost.}
Every training job ran on 4 GPUs with 96 GB of memory each.
\Cref{tab:cost} gives the training time of the single-pass runs and the share of sampling and teacher scoring in it.

\begin{table}[h]
  \caption{\textbf{Where the time of single-pass training goes.} Training time in GPU-hours and the shares of its parts; for Semi-OPD, sampling is the offline sampling. For G-OPD, teacher scoring includes the reference model. For OPSD, the time is the mean over training seeds.}
  \label{tab:cost}
  \centering
  \small
  \begin{tabular}{@{}llrrrrr@{}}
\toprule
Method & Student & GPU-h & Sampling & Teacher scoring & Both & Student pass and update \\
\midrule
OPD & Base & 70.7 & 76\% & 9\% & 84\% & 16\% \\
OPD & Non-thinking & 14.3 & 58\% & 14\% & 72\% & 28\% \\
G-OPD & Base & 79.5 & 71\% & 12\% & 83\% & 17\% \\
G-OPD & Non-thinking & 17.4 & 53\% & 21\% & 73\% & 27\% \\
Semi-OPD & Non-thinking & 6.8 & 44\% & 20\% & 64\% & 36\% \\
OPSD & Non-thinking & 1.3 & 77\% & 6\% & 82\% & 18\% \\
\bottomrule
\end{tabular}

\end{table}

\section{Additional Results}
\label{app:results}

\begin{figure}[h]
  \centering
  \includegraphics[width=\textwidth]{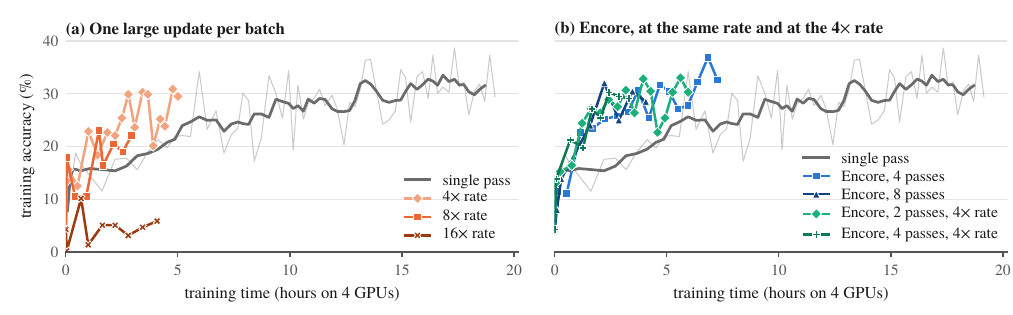}
  \caption{\textbf{Training accuracy of the runs behind \cref{tab:lrmain}} (OPD, base student, one optimizer update per pass). Accuracy of each sampled batch during training against training time. Each run is shown up to its last evaluated checkpoint; the single-pass reference is smoothed over 5 batches, with its raw values in light gray. (a) Single-pass training at 4, 8 and 16 times the learning rate. (b) Encore at the reference rate, and Encore combined with the $4\times$ rate.}
  \label{fig:lrcurves}
\end{figure}

\textbf{Large updates and Encore: training curves and all checkpoints.}
\Cref{fig:lrcurves} shows the training accuracy of every run of the comparison in \cref{tab:lrmain}, and \cref{tab:lr} lists every evaluated checkpoint.
A row of \cref{tab:lrmain} is the last checkpoint of its arm, averaged with the checkpoint one sampled batch earlier where both were evaluated; Encore with 2 passes at the $4\times$ rate is taken after 18 updates, the number of updates of the single-pass run at that rate.

\begin{table}[h]
  \caption{\textbf{Large updates, Encore, and their combination} (OPD, base student, one optimizer update per pass; reference learning rate $4 \times 10^{-6}$). Accuracy (\%) at the listed checkpoint and its paired difference to the single-pass reference. Arms with the same product of rate and passes move the student equally far per batch. Time is training time in hours on 4 GPUs.}
  \label{tab:lr}
  \centering
  \small
  \begin{tabular}{@{}lccrrrcc@{}}
\toprule
Arm & Learning rate & Passes & Batches & Steps & Time (h) & Accuracy & vs.\ single pass \\
\midrule
Single pass & $4\times10^{-6}$ & 1 & 72 & 72 & 19.39 & 21.2 & -- \\
Single pass, 4$\times$ rate & $1.6\times10^{-5}$ & 1 & 17 & 17 & 5.00 & 19.6 & $-1.6\pm0.9$ \\
Single pass, 4$\times$ rate & $1.6\times10^{-5}$ & 1 & 18 & 18 & 5.26 & 19.7 & $-1.5\pm0.7$ \\
Single pass, 8$\times$ rate & $3.2\times10^{-5}$ & 1 & 8 & 8 & 2.93 & 17.1 & $-4.2\pm1.0$ \\
Single pass, 8$\times$ rate & $3.2\times10^{-5}$ & 1 & 9 & 9 & 3.21 & 15.9 & $-5.3\pm1.0$ \\
Single pass, 16$\times$ rate & $6.4\times10^{-5}$ & 1 & 9 & 9 & 4.71 & 7.4 & $-13.9\pm2.0$ \\
\midrule
Encore, 4 passes & $4\times10^{-6}$ & 4 & 17 & 68 & 7.26 & 21.1 & $-0.2\pm0.7$ \\
Encore, 4 passes & $4\times10^{-6}$ & 4 & 18 & 72 & 7.64 & 19.5 & $-1.7\pm0.8$ \\
Encore, 8 passes & $4\times10^{-6}$ & 8 & 8 & 64 & 4.06 & 19.7 & $-1.6\pm0.8$ \\
Encore, 8 passes & $4\times10^{-6}$ & 8 & 9 & 72 & 4.65 & 19.6 & $-1.6\pm0.6$ \\
\midrule
Encore, 2 passes, 4$\times$ rate & $1.6\times10^{-5}$ & 2 & 9 & 18 & 3.17 & 20.1 & $-1.1\pm0.9$ \\
Encore, 2 passes, 4$\times$ rate & $1.6\times10^{-5}$ & 2 & 18 & 36 & 6.31 & 20.4 & $-0.8\pm0.7$ \\
Encore, 4 passes, 4$\times$ rate & $1.6\times10^{-5}$ & 4 & 9 & 36 & 3.76 & 20.0 & $-1.3\pm0.8$ \\
\bottomrule
\end{tabular}

\end{table}

\textbf{Movement on a batch.}
At the last pass on a batch, the divergence of the student from the sampler is 4, 19 and 44 nats per response with 2, 4 and 8 anchored passes on the base student, and 2, 9 and 22 on the non-thinking student (main runs).
In the runs of \cref{fig:anchor} it is 23 and 55 nats with Encore at 4 and 8 passes, and 172 and 1,182 without the anchor.
A reused pass takes 16\% of the time of a pass that samples on the base student and 28\% on the non-thinking student.

\textbf{Training without the anchor.}
\Cref{fig:noanchor} shows the training accuracy and the gradient norm of the runs in \cref{fig:anchor}.
With Encore the training accuracy reaches the level of single-pass training; without the anchor it stalls with 4 passes and swings with 8, averaging 20\% and 15\% over the second half of training against 31\% and 29\% with Encore and 30\% in single-pass training.
The gradient norm is shown before gradient clipping (at 1.0, \cref{app:setup}), so a larger norm is not a proportionally larger step.
With Encore it shrinks over the passes on a batch, on average to 36\% of its first-pass value at the eighth pass.
Without the anchor it grows, to 149\%, stays above 1.0 at every step (median 3.5 and 3.8 at 4 and 8 passes, against 1.1 and 1.4 with Encore), and reaches 28 on the last batch of the run with 8 passes, right before the final checkpoint.

\par\medskip\noindent
\begin{minipage}{\textwidth}
  \centering
  \includegraphics[width=\textwidth]{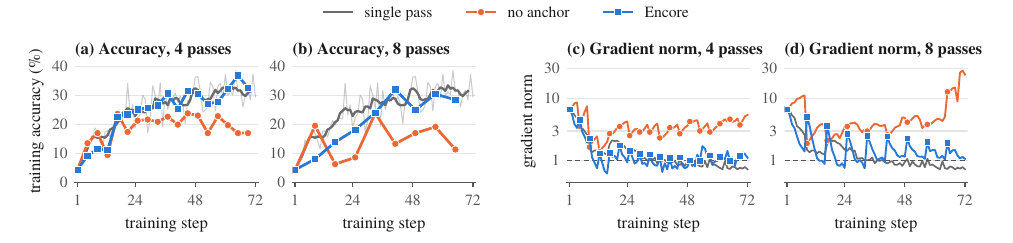}
  \captionof{figure}{\textbf{Training without the anchor} (OPD, base student; the runs of \cref{fig:anchor}). (a, b) Training accuracy: the share of correct responses in each sampled batch; the single-pass run is smoothed over 5 batches, with its raw values in light gray. (c, d) Norm of the gradient at every training step, before gradient clipping rescales it to at most 1.0 (dashed line); markers are the steps that sample a batch.}
  \label{fig:noanchor}
\end{minipage}

\clearpage
\section{Gradient Alignment: Settings and Numbers}
\label{app:grad}

This appendix gives the settings of the measurement in \cref{sec:gradient}, the numbers behind \cref{fig:grad}, and a simple model that turns them into the alignment that reuse gives up against fresh batches.

\textbf{Rollouts.}
At a checkpoint of single-pass OPD training, the checkpoint itself samples 8 responses for each of 256 training prompts that the run has not used, at temperature 1 and with the length cap of training (16,384 tokens for the base student, 4,096 for the non-thinking student).
All checkpoints of both students use the same 256 prompts.

\textbf{Gradients.}
On these 2,048 responses we compute two gradients of the same form, $-\sum_t w_t\, \nabla_\theta \log \pit(y_t \mid s_t)$ summed over the tokens of the responses, with respect to all weights.
Under OPD's reward, $w_t$ is the reward $r_t$ of \cref{eq:opdgrad}, as in the first pass on a batch.
Under the outcome reward, $w_t$ is the same for all tokens of a response: the group-relative advantage of GRPO, which is the correctness of the response minus the mean over the 8 responses to its prompt, divided by their standard deviation.
A prompt whose responses are all correct or all wrong has no gradient under the outcome reward; \cref{tab:grad} lists the number of prompts with both (``Mixed'').
We divide the prompts into 8 groups of 32 and compute one gradient per group and reward.
All quantities below are functions of the inner products between these 8 gradients.

\textbf{Cosine between disjoint batches.}
For two disjoint sets of $k$ groups, we sum the gradients within each set and take the cosine between the two sums.
\Cref{tab:grad} reports the mean over all choices of the two sets, for batches of 32, 64 and 128 prompts ($k = 1, 2, 4$, with 28, 210 and 35 choices).
The value at 128 prompts is the one in \cref{fig:grad}; 64 prompts with 8 responses each is the batch of our training runs.
Under OPD's reward, the cosines of the single splits at 128 prompts lie within 0.1 of each other at every checkpoint.
Under the outcome reward they range from $-0.08$ to $0.10$, and between 29\% and 61\% of the inner products between two groups are negative.

\begin{table}[h]
  \caption{\textbf{Gradient alignment at checkpoints of single-pass OPD.} Step: number of passes before the checkpoint. Correct: share of the 2,048 sampled responses that are correct. Mixed: prompts, out of 256, with both correct and wrong responses. $f$: shared fraction of the gradient of a prompt. 32, 64, 128: cosine between the gradients of two disjoint batches of that many prompts, with 8 responses per prompt. Under the outcome reward the estimate of $f$ is not positive at two checkpoints.}
  \label{tab:grad}
  \centering
  \small
  \begin{tabular}{@{}lrrr@{\qquad}rrrr@{\qquad}rrrr@{}}
\toprule
 & & & & \multicolumn{4}{c@{\qquad}}{OPD reward} & \multicolumn{4}{c}{Outcome reward} \\
\cmidrule(r{2em}){5-8} \cmidrule{9-12}
Student & Step & Correct & Mixed & $f$ (\%) & 32 & 64 & 128 & $f$ (\%) & 32 & 64 & 128 \\
\midrule
Non-thinking & 0 & 34\% & 139 & 27 & $0.930$ & $0.964$ & $0.982$ & 0.026 & $0.009$ & $0.017$ & $0.033$ \\
 & 8 & 35\% & 109 & 4.3 & $0.593$ & $0.744$ & $0.853$ & 0.057 & $0.019$ & $0.036$ & $0.069$ \\
 & 16 & 33\% & 87 & 0.59 & $0.160$ & $0.275$ & $0.431$ & $\le 0$ & $-0.004$ & $-0.008$ & $-0.017$ \\
 & 24 & 33\% & 98 & 0.27 & $0.081$ & $0.149$ & $0.259$ & 0.026 & $0.009$ & $0.017$ & $0.033$ \\
 & 48 & 33\% & 93 & 0.16 & $0.050$ & $0.095$ & $0.174$ & 0.027 & $0.010$ & $0.017$ & $0.033$ \\
 & 72 & 34\% & 100 & 0.14 & $0.043$ & $0.083$ & $0.153$ & 0.048 & $0.015$ & $0.030$ & $0.059$ \\
\midrule
Base & 0 & 6\% & 65 & 25 & $0.917$ & $0.956$ & $0.978$ & 0.031 & $0.010$ & $0.019$ & $0.038$ \\
 & 24 & 27\% & 122 & 2.6 & $0.455$ & $0.629$ & $0.774$ & 0.004 & $0.002$ & $0.003$ & $0.005$ \\
 & 48 & 30\% & 117 & 0.55 & $0.151$ & $0.263$ & $0.417$ & 0.012 & $0.003$ & $0.008$ & $0.016$ \\
 & 72 & 33\% & 120 & 0.41 & $0.117$ & $0.209$ & $0.346$ & $\le 0$ & $-0.005$ & $-0.009$ & $-0.017$ \\
\bottomrule
\end{tabular}

\end{table}

\textbf{The shared fraction.}
To summarize a checkpoint by one number, write the gradient of prompt $p$ as $g_p = g + \xi_p$, where $g$ is the direction shared by all prompts and $\xi_p$ is the part specific to the prompt, with mean zero and independent across prompts.
The shared fraction is $f = \|g\|^2 / \E\|g_p\|^2$.
The gradient of a group of $m$ prompts is $m\, g + \sum_p \xi_p$, so the inner product between two different groups estimates $m^2 \|g\|^2$ and the squared norm of a group estimates $m^2 \|g\|^2 + m\, \E\|\xi_p\|^2$; we estimate $f$ from the means of the two over the 8 groups.
The gradient of a batch of $n$ prompts then has the cosine
\begin{equation}
  c(n) = \frac{\|g\|}{\sqrt{\|g\|^2 + \E\|\xi_p\|^2 / n}} = \frac{1}{\sqrt{1 + (1/f - 1)/n}}
  \label{eq:cn}
\end{equation}
with the shared direction, and two disjoint batches of $n$ prompts have the cosine $c(n)^2$ with each other.
With the estimated $f$, $c(n)^2$ is within 0.007 of every measured cosine of \cref{tab:grad}.
This is not an independent test, since $f$ and the cosines are computed from the same inner products; it shows that one number per checkpoint and reward summarizes them.
Under the outcome reward, $f$ is poorly determined at every checkpoint.

\textbf{What reuse gives up.}
To first order, $K$ passes on one batch move the student $K$ times along the gradient of that batch, so the direction moved has the cosine $c(n)$ with the shared direction for any $K$.
One pass on each of $K$ fresh batches moves it along the gradient of $Kn$ prompts, with the cosine $c(Kn)$.
\Cref{tab:gradmodel} compares the two at the batch size of our runs, $n = 64$, for an equal number of passes.

\begin{table}[h]
  \caption{\textbf{Alignment with the shared direction: one reused batch against fresh batches}, from \cref{eq:cn} with $n = 64$ and the shared fractions of \cref{tab:grad}. One batch, reused: $c(64)$, for any number of passes on the batch. Fresh batches: $c(64\, K)$, for one pass on each of $K = 2, 4, 8$ batches. The values are computed from the model and not measured; no value is given where the estimate of $f$ is not positive.}
  \label{tab:gradmodel}
  \centering
  \small
  \begin{tabular}{@{}lr@{\qquad}rrrr@{\qquad}rrrr@{}}
\toprule
 & & \multicolumn{4}{c@{\qquad}}{OPD reward} & \multicolumn{4}{c}{Outcome reward} \\
\cmidrule(r{2em}){3-6} \cmidrule{7-10}
 & & One batch, & \multicolumn{3}{c@{\qquad}}{Fresh batches} & One batch, & \multicolumn{3}{c}{Fresh batches} \\
Student & Step & reused & 2 & 4 & 8 & reused & 2 & 4 & 8 \\
\midrule
Non-thinking & 0 & $0.980$ & $0.990$ & $0.995$ & $0.997$ & $0.128$ & $0.180$ & $0.250$ & $0.343$ \\
 & 8 & $0.862$ & $0.923$ & $0.959$ & $0.979$ & $0.188$ & $0.262$ & $0.358$ & $0.476$ \\
 & 16 & $0.524$ & $0.656$ & $0.776$ & $0.867$ & -- & -- & -- & -- \\
 & 24 & $0.385$ & $0.508$ & $0.641$ & $0.763$ & $0.128$ & $0.180$ & $0.250$ & $0.344$ \\
 & 48 & $0.309$ & $0.417$ & $0.544$ & $0.676$ & $0.129$ & $0.182$ & $0.253$ & $0.346$ \\
 & 72 & $0.287$ & $0.391$ & $0.515$ & $0.647$ & $0.174$ & $0.242$ & $0.332$ & $0.446$ \\
\midrule
Base & 0 & $0.977$ & $0.988$ & $0.994$ & $0.997$ & $0.139$ & $0.194$ & $0.270$ & $0.368$ \\
 & 24 & $0.791$ & $0.878$ & $0.933$ & $0.965$ & $0.048$ & $0.068$ & $0.095$ & $0.134$ \\
 & 48 & $0.513$ & $0.645$ & $0.767$ & $0.860$ & $0.088$ & $0.124$ & $0.174$ & $0.243$ \\
 & 72 & $0.457$ & $0.587$ & $0.716$ & $0.824$ & -- & -- & -- & -- \\
\bottomrule
\end{tabular}

\end{table}

At the start of training, OPD has almost nothing to gain from fresh batches: one batch has a cosine of 0.98 with the shared direction on both students, and eight fresh batches have 0.997.
Under the outcome reward one batch has 0.13 to 0.14, and four fresh batches double it, because a cosine dominated by the prompt-specific part grows as $\sqrt{n}$.
During training, the shared fraction under OPD's reward falls by about two orders of magnitude, from 27\% to 0.14\% on the non-thinking student and from 25\% to 0.41\% on the base student.
The alignment of one batch falls with it, to 0.29 and 0.46 after 72 passes, where four fresh batches would have 0.52 and 0.72.
By this model, the alignment that reuse gives up therefore grows during training, while the accuracy of Encore's final checkpoints shows no corresponding loss (\cref{tab:main}): alignment at the measured checkpoints is not the whole account of why reuse costs so little late in training.

\textbf{What the model leaves out.}
The model is first order: it assumes that the gradient on a batch does not change over the passes on it, whereas the re-scored reward changes it at every pass (\cref{app:passes} shows how its norm falls).
It treats the specific parts of different prompts as independent.
And the measurements are at checkpoints of single-pass training on one training seed, with the same 256 prompts at every checkpoint; we have no measurement along an Encore run.

\clearpage
\section{Choosing the Number of Passes}
\label{app:passes}

This appendix gives the rule proposed in \cref{sec:discussion} and the measurements behind it.
No run was trained with the rule; all numbers come from runs with a fixed number of passes.

\textbf{The rule.}
Let $g_k$ be the gradient at the $k$-th pass on a batch, $c_{\text{fresh}}$ the time of a pass that samples a batch and scores it with the target, and $c_{\text{reuse}}$ the time of a reused pass.
Under plain gradient descent with step size $\eta$, an update lowers its loss by about $\eta \|g\|^2$ to first order.
A further pass on the batch therefore makes progress at a rate of about $\eta \|g_k\|^2 / c_{\text{reuse}}$, and the first pass on a fresh batch at about $\eta \|g_1\|^2 / c_{\text{fresh}}$.
The further pass is worth its time while
\begin{equation}
  \label{eq:rule}
  \frac{\|g_k\|}{\|g_1\|} \;\ge\; \sqrt{\frac{c_{\text{reuse}}}{c_{\text{fresh}}}} .
\end{equation}
Both sides are measured during training, and there is no threshold to tune: the more expensive sampling is relative to an update, the longer a batch is kept.
Our runs use AdamW with gradient clipping, so the applied step does not shrink in proportion to the gradient norm.
If the step had a fixed length, progress would grow with $\|g\|$ and not with its square, and the threshold would be the cost ratio $c_{\text{reuse}} / c_{\text{fresh}}$ itself.

\begin{figure}[ht]
  \centering
  \includegraphics[width=\textwidth]{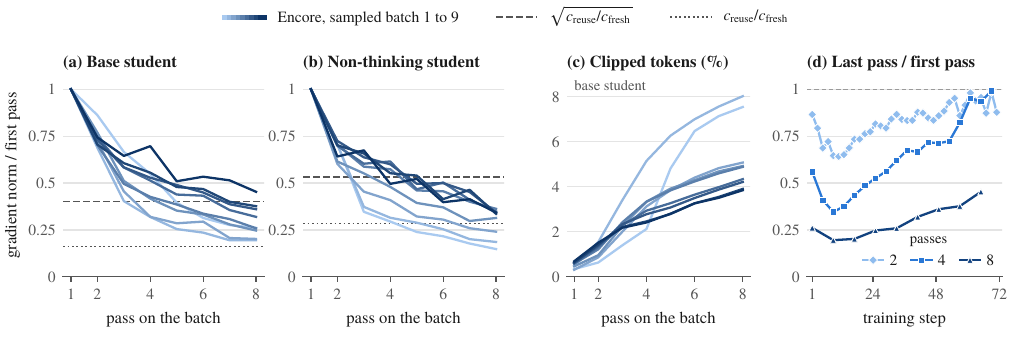}
  \caption{\textbf{What a batch shows over its passes} (OPD). (a, b) Gradient norm relative to the first pass on the same batch, for each sampled batch of the Encore runs with 8 passes. The dashed line is the threshold of \cref{eq:rule}, and the dotted line is the cost ratio, the threshold for a step of fixed length. (c) Share of tokens outside the clip range for the batches in (a). (d) Gradient norm at the last pass relative to the first, for each sampled batch of the Encore runs with 2, 4 and 8 passes on the base student.}
  \label{fig:passes}
\end{figure}

\textbf{Measurements.}
A reused pass takes 16\% of the time of a pass that samples on the base student and 28\% on the non-thinking student, which puts the threshold of \cref{eq:rule} at 0.40 and 0.53.
With Encore, the gradient norm falls over the passes on every batch (\cref{fig:passes}a, b), on average to 30\% of its first-pass value at the eighth pass on the base student and to 29\% on the non-thinking student, and the share of clipped tokens rises (\cref{fig:passes}c).
Without the anchor the gradient norm gives no such signal: in the runs of \cref{fig:noanchor} it grows over the passes on a batch, on average to 149\% of its first-pass value at the eighth pass, where Encore in the same setting falls to 36\%.
Applied after the fact to the runs with 8 passes, \cref{eq:rule} keeps a batch for 2 to 5 passes on the non-thinking student and, on the base student, for 2 to 5 passes on the first five batches and for 6 or more afterwards.

\textbf{Limits.}
The gradient norm shrinks within a batch mostly early in training (\cref{fig:passes}d).
On the base student, the first-pass norm falls from 8.7 on the first batch to 2.1 on the ninth, while the norm at the eighth pass stays between 0.8 and 1.1 from the third batch on.
With 2 and 4 passes, the last pass has 82\% to 99\% of the first-pass norm on the last four batches.
In the later plateau the rule therefore keeps a batch for as long as it is allowed to, and the number of passes has to come from elsewhere, for example from a cap.
Whether such a rule beats a fixed number of passes is open.

\end{document}